%% file: main.tex
\documentclass[10pt,twocolumn,letterpaper]{article}
\usepackage[pagenumbers]{cvpr}
\input{preamble}
\input{spacing}
\definecolor{cvprblue}{rgb}{0.21,0.49,0.74}
\usepackage[pagebackref,breaklinks,colorlinks,allcolors=cvprblue]{hyperref}
\usepackage[capitalize]{cleveref}
\crefname{section}{Sec.}{Secs.}
\Crefname{section}{Section}{Sections}
\crefname{table}{Tab.}{Tabs.}
\Crefname{table}{Table}{Tables}
\newcommand{\std}[1]{{\scriptsize$\pm$#1}}
\input{sec/numbers}

\title{Third-Person Imitation without Paired Data \\ via Grounded Subtasks and a Stage-Level World Model}
\author{\input{authors}\\[-26pt]}

\begin{document}
\maketitle
\input{fig/teaser}
\input{sec/0_abstract}
\input{sec/1_intro}
\input{sec/2_related}
\input{sec/3_method}
\input{sec/4_experiments}
\input{sec/5_conclusion}
\input{sec/6_llm_statement}
{
    \small
    \bibliographystyle{ieeenat_fullname}
    \bibliography{refs}
}
\end{document}

%% file: preamble.tex
\usepackage{latexml}
\usepackage{cuted}
\usepackage{caption}
\usepackage{colortbl}
\definecolor{oursrow}{HTML}{EAF0F7}
\usepackage{pifont}
\newcommand{\cmark}{\ding{51}}
\newcommand{\xmark}{\ding{55}}
\usepackage{array}

%% file: spacing.tex
\usepackage{microtype}
\renewcommand{\paragraph}[1]{\par\vspace{.5em}\noindent\textbf{#1}\hspace{.5em}}
\AtBeginDocument{\parfillskip=0pt plus .8\columnwidth\relax}

%% file: sec/numbers.tex
\newcommand{\oursAvg}{37.9}
\newcommand{\oursStd}{0.7}
\newcommand{\oursSone}{38.5}
\newcommand{\oursStwo}{33.2}
\newcommand{\oursXone}{39.5}
\newcommand{\oursXtwo}{40.9}
\newcommand{\oursProg}{55.5}
\newcommand{\oursRel}{0.95}
\newcommand{\bAvg}{17.1}
\newcommand{\gtTextSone}{33.8}
\newcommand{\privSone}{51.6}
\newcommand{\waGeoR}{77.5}
\newcommand{\waMllmR}{43.2}
\newcommand{\waOfficial}{45.5}
\newcommand{\waOfficialMllm}{19.3}
\newcommand{\waClOurs}{23.8}
\newcommand{\waClBase}{9.8}
\newcommand{\waClPriv}{67.4}
\newcommand{\mllmCmdsAvg}{20.3}

%% file: authors.tex
Zihao Wang \quad Chuanyi Zhang \quad Wenxin Fang \quad Junming Zhang\\[2pt]
{\normalsize Hohai University}\\
{\tt\small \{250214020010, 20231104, 250214020009, 20241807\}@hhu.edu.cn}

%% file: fig/teaser.tex
\newcommand{\teasercaption}{\textbf{Imitation without paired data.} A robot trained only on its own data watches one video of a UR5e from a new camera. (a)~Paired data are needed per demonstrator and camera. (b)~A multimodal large language model (MLLM) calls the white mug grey and does not say which plate, so language-conditioned behavior cloning (LCBC) moves the red mug and fails. (c)~Our parser grounds the state changes in the robot's scene. A policy reaches each stage's outcome (decoded without the robot) imagined by a world model. Success rates from \cref{tab:main}.}
\iflatexml
\begin{figure*}
\centering
\includegraphics[width=\linewidth]{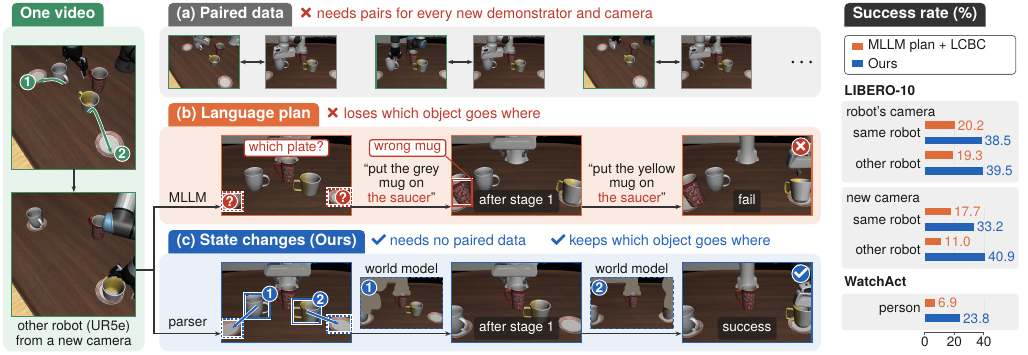}
\caption{\teasercaption}
\label{fig:teaser}
\end{figure*}
\else
\begin{strip}
\centering
\includegraphics[width=\linewidth]{fig/teaser_image.pdf}
\captionsetup{hypcap=false}
\captionof{figure}{\teasercaption}
\captionsetup{hypcap=true}
\label{fig:teaser}
\end{strip}
\fi

%% file: sec/0_abstract.tex
\begin{abstract}
Recent third-person imitation methods for multi-stage robot manipulation often rely on paired demonstrator and robot data, which are costly to collect for each new demonstrator and camera.
While a multimodal large language model (MLLM) can generate a language plan from the demonstration video without such data, the plan lacks the precise positions needed to distinguish similar objects and to determine where each object is placed.
To address both of these limitations, we propose the \textbf{Semantic-Stage Bridged World Model (SSB-WM)}, a framework that imitates a task from a single demonstration video by reproducing the state change of each manipulation stage.
At the core of SSB-WM is a stage-level world model that imagines the robot's scene after each state change.
The imagined scene serves as the subgoal of a goal-conditioned policy.
Since the world model needs nothing from the video except the state changes, SSB-WM is trained only on the robot's own data and requires no paired data.
We further design a parser that converts each state change in the video into a subtask grounded in the robot's scene, without using a large language model.
Each subtask specifies the object and its target by their positions.
To the best of our knowledge, SSB-WM is the first framework that uses a stage-level world model trained only on the robot's own data to imitate third-person videos.
On unseen LIBERO-10 tasks demonstrated by four robot arms, SSB-WM achieves over twice the success rate of a language-plan baseline and outperforms MimicPlay and UniSkill.
Specifically, SSB-WM retains 95\% of its success rate when the demonstrator or the camera changes, while the language-plan baseline retains only 80\%.
SSB-WM also completes over three times as many tasks as the language-plan baseline when imitating the real-world human videos of the WatchAct benchmark.
Furthermore, ablation studies show that the subgoals imagined by the world model generalize better to unseen scenes than subgoals from other sources.
\end{abstract}

%% file: sec/1_intro.tex
\section{Introduction}
\label{sec:intro}

Humans can watch someone perform a multi-stage manipulation task once and repeat it in their own surroundings.
A robot with this ability could learn a new task from a single video of a person or another robot~\cite{argall2009survey,ravichandar2020recent,bahl2022whirl,jain2024vid2robot,wang2023mimicplay,kareer2024egomimic} and would need no further teleoperation.
The robot should apply the changes in the video to the same objects in the same order in its workspace.
Such third-person imitation~\cite{stadie2017third} is difficult because the demonstrator has another body and is filmed by an unknown camera in another scene (\cref{fig:teaser}).

Most methods rely on paired data, such as demonstrations paired across embodiments~\cite{yu2018daml,jain2024vid2robot,host2026,seetraceact2026,he2026demojepa} or time-aligned multi-view videos~\cite{sermanet2018tcn,liu2018imitation}, to learn the correspondence between demonstrator and robot.
Others use demonstrations by other embodiments~\cite{zakka2021xirl} or human play in the robot's workspace~\cite{wang2023mimicplay,xu2023xskill}.
This correspondence covers only the training demonstrators and cameras, so such data are needed for each new demonstrator and camera (\cref{fig:teaser}a).

A second line of work converts the video into a language plan with a multimodal large language model (MLLM)~\cite{watchact2026,wang2024seedo,ye2025supermimic} and executes this plan with a language-conditioned policy.
Although this requires no demonstrator data, the plan is spatially ambiguous~\cite{watchact2026} because language loses the positions that placement depends on.
In \cref{fig:teaser}b the plan misnames a mug and does not say which plate to use, so the policy moves the wrong mug (\cref{sec:main}).

To address both of these limitations, we propose the \textbf{Semantic-Stage Bridged World Model (SSB-WM)}, a framework that imitates the state change made in each stage of the video (\cref{fig:method}).
Our key insight is that a multi-stage task is defined by the state changes it makes to the scene, such as a bowl placed in a drawer or a stove turned on.
These changes are invariant to the demonstrator's embodiment and the camera viewpoint, so imitating them requires no paired data (\cref{fig:teaser}c).
Once a change is expressed in the robot's scene, it refers to objects by their positions and is no longer spatially ambiguous.
The robot can then predict the outcome of the change from its own data.
Early programming-by-demonstration systems~\cite{ikeuchi1994toward,kuniyoshi1994learning} exploited this idea with object models and hand-crafted skills. Doing so with learned models and no demonstrator data raises two challenges.
\looseness=-1

The first challenge is grounding each change in the robot's scene.
The change must be recovered from an uncalibrated monocular video in which the demonstrator occludes the objects it moves, and identical objects can be distinguished only by their positions.
SSB-WM therefore uses a parser that tracks the demonstrated objects and aligns the demonstrated scene with the robot's scene through the objects they share, without using a large language model.
The parser turns each stage into a subtask, which names an object and its target or an articulated object and its new state.
This grounding by position resolves the spatial ambiguity of a language plan.

The second challenge is executing each subtask in the robot's scene.
Although a subtask names an object and its target, a goal-conditioned policy needs a goal that shows the scene after the subtask.
Demonstration frames cannot serve as this goal because they show another body from another camera.
Generated goal images~\cite{black2024susie} are costly and degrade in unseen scenes, and retrieved outcomes require data from the test scene (\cref{sec:ablations}).
SSB-WM therefore uses a stage-level world model, which imagines the outcome of each subtask with a single forward pass in the feature space of a frozen visual encoder.
The policy acts toward this imagined subgoal in the robot's own view, and a critic compares the observation with this subgoal to decide when the stage is complete.
Such a subgoal specifies the final configuration of the scene, which a language instruction leaves open.
Because each subtask is grounded in the robot's scene, these three modules are trained only on the robot's own data, and SSB-WM needs neither paired data nor a language instruction.

We evaluate SSB-WM on unseen LIBERO-10 tasks~\cite{liu2023libero} demonstrated by four robot arms from the robot's camera or new cameras, and on the real-world human videos of WatchAct~\cite{watchact2026}.
Our main contributions are as follows.
\vspace{-2pt}\begin{itemize}\setlength{\itemsep}{1pt}\setlength{\parskip}{0pt}
\item To the best of our knowledge, SSB-WM is the first framework that uses a stage-level world model trained only on the robot's own data to imitate third-person videos. It requires no paired data and imitates a multi-stage task from one video whose demonstrator and camera are unknown.
\looseness=-1
\item We introduce a parser that turns a monocular RGB video into subtasks grounded in the robot's scene without a large language model or paired data. Without any human video in training, it parses real-world human videos more accurately than general-purpose MLLMs.
\item We propose a stage-level world model whose prediction is both the policy's subgoal and the critic's reference. Its subgoals generalize better to unseen scenes than generated goal images and regressed or retrieved goals.
\looseness=-1
\item SSB-WM succeeds in \oursAvg\% of 1,900 LIBERO-10 episodes, more than twice the \bAvg\% of a language-plan baseline, while MimicPlay and UniSkill~\cite{wang2023mimicplay,kim2025uniskill} stay below 5\%. It retains 95\% of its success rate when another robot or a new camera replaces the robot's own demonstration.
On real-world human videos SSB-WM completes \waClOurs\% of the tasks, over three times the 6.9\% of the language-plan baseline.
\end{itemize}

%% file: sec/2_related.tex
\section{Related work}
\label{sec:related}
\input{tab/settings}

\paragraph{Third-person imitation with demonstrator data.}
Most work on third-person imitation learns how the demonstrator's observations relate to the robot's.
Early methods learn this relation for one task and mostly use it as a reward for reinforcement learning~\cite{stadie2017third,sermanet2018tcn,liu2018imitation,smith2020avid,zakka2021xirl}.
Recent video-conditioned policies imitate new tasks from data that pair demonstrations with robot trajectories of the same task~\cite{yu2018daml,jain2024vid2robot,host2026,seetraceact2026,wamttt2026,vivla2025,osviwm2025,watch2026,he2026demojepa}.
XSkill and MimicPlay avoid explicit pairs but record human play in the robot's scene with its cameras~\cite{xu2023xskill,wang2023mimicplay}, and UniSkill learns embodiment-agnostic skills from human and robot video corpora~\cite{kim2025uniskill}.
Co-training on egocentric human data~\cite{kareer2024egomimic} and converting human videos into robot videos~\cite{lepert2025phantom,li2025h2r} also require human video in training.
The learned correspondence covers only the training demonstrators and cameras.
SSB-WM instead imitates state changes that need no correspondence and is trained only on the robot's own data (\cref{tab:settings}).

\paragraph{Language plans and object-centric transfer.}
Other methods describe the demonstration explicitly and need no paired data.
Programming by demonstration recognized assembly operations from observation and mapped them to robot motions through models of the objects and tasks~\cite{ikeuchi1994toward,kuniyoshi1994learning}.
Recent training-free pipelines translate a demonstration into language subtasks or programs with a frozen MLLM~\cite{ye2025supermimic,wang2024seedo,rapid2026}, but a language plan remains spatially ambiguous.
Benchmarks of imitation from human video show that general-purpose models parse demonstrations poorly~\cite{watchact2026,imitatorgame2026,roboreel2026}, and the concurrent IAE builds a parser specific to WatchAct~\cite{iae2026}.
Object-centric methods extract object motion or object relations from the video~\cite{zhu2024orion,li2024okami,bharadhwaj2024track2act,xu2024im2flow2act,wen2024atm,vidact2026,tdv2026} and mostly require RGB-D video or a calibrated camera.
Real-to-sim-to-real methods learn each task in a simulated reconstruction of the demonstration~\cite{video2sim2real2026,dexone2many2026}.
The concurrent PEWAM conditions a world-action model on object keypoint trajectories from simulator poses or a calibrated RGB-D camera that the robot also uses~\cite{pewam2026}.
Our parser instead recovers which object moved where from an uncalibrated monocular RGB video and grounds each stage as a subtask in the robot's scene.

\paragraph{World models and subgoals for manipulation.}
World models predict how a scene will change, and a policy can use their predictions as goals.
Video prediction policies generate future frames and convert them into actions~\cite{du2023unipi,ko2024avdc}, and SuSIE and related methods generate a subgoal image from an instruction or a goal image~\cite{black2024susie,brooks2023instructpix2pix,vista2026,dreamcan2026}.
World-action models predict video and actions jointly or a latent subgoal in feature space~\cite{dreamzero2026,zerowam2026,lawam2026}.
DINO-WM and V-JEPA 2 learn step-level dynamics on frozen self-supervised features~\cite{zhou2025dinowm,assran2025vjepa2}, and temporally abstract models predict the outcome of a skill, an option or the next stage of a task~\cite{sutton1999options,shi2022skimo,hafner2022director,stagewam2026,zhang2026hjepa}.
Most of these models take the task from an instruction that leaves the placement open or from a goal image of the test scene.
Such an image does not exist when another demonstrator shows the task from another camera.
Our stage-level world model instead takes the task from a subtask grounded by object and target boxes in the robot's current view and predicts the outcome of a whole stage with a single forward pass.
Its subgoals thus generalize better to unseen scenes than other subgoal sources (\cref{sec:ablations}).

%% file: tab/settings.tex
\begin{table}[t]
\centering
\caption{\textbf{Requirements of video-imitation methods.} A check marks a method that works without paired data and without human video in training, handles unseen tasks and needs neither depth input nor a large language model (LLM). SSB-WM is the only method that meets all five requirements.}
\label{tab:settings}
\footnotesize
\setlength{\tabcolsep}{4.2pt}
\begin{tabular}{@{}lccccc@{}}
\toprule
& \shortstack{w/o\\pairs} & \shortstack{w/o\\human} & \shortstack{Unseen\\tasks} & \shortstack{w/o\\depth} & \shortstack{w/o\\LLM} \\
\midrule
MimicPlay~\cite{wang2023mimicplay} & \cmark & \xmark & \xmark & \cmark & \cmark \\
XSkill~\cite{xu2023xskill} & \cmark & \xmark & \cmark & \cmark & \cmark \\
Im2Flow2Act~\cite{xu2024im2flow2act} & \cmark & \xmark & \xmark & \xmark & \cmark \\
UniSkill~\cite{kim2025uniskill} & \cmark & \xmark & \xmark & \cmark & \cmark \\
OSVI-WM~\cite{osviwm2025} & \xmark & \xmark & \cmark & \xmark & \cmark \\
ViVLA~\cite{vivla2025} & \xmark & \xmark & \cmark & \cmark & \cmark \\
Demo-JEPA~\cite{he2026demojepa} & \xmark & \cmark & \cmark & \cmark & \cmark \\
PEWAM~\cite{pewam2026} & \cmark & \cmark & \cmark & \xmark & \cmark \\
SeeDo~\cite{wang2024seedo} & \cmark & \cmark & \cmark & \xmark & \xmark \\
Super-Mimic~\cite{ye2025supermimic} & \cmark & \cmark & \cmark & \xmark & \xmark \\
\rowcolor{oursrow}
\textbf{SSB-WM (Ours)} & \cmark & \cmark & \cmark & \cmark & \cmark \\
\bottomrule
\end{tabular}
\end{table}

%% file: sec/3_method.tex
\section{Method}
\label{sec:method}

\input{fig/method}

\subsection{Problem formulation}
\label{sec:setting}
The robot is given one video $V=(v_1,\dots,v_N)$ of a person or any robot arm performing a task of $K$ stages and must perform the same task in its own scene from its own initial state.
The number of stages $K$ and the camera of $V$ are unknown, the demonstrated initial state differs from the robot's, and no language instruction is given.
The robot observes an agent-view image $I_t$ and a wrist image $I^{\mathrm{w}}_t$ at each step $t$ together with its proprioception $q_t$, and it executes an action $a_t$.
The parameters of its own camera are known.
The robot succeeds if the goal predicate $G\in\{0,1\}$ of the task holds on the scene state $x_t$ within $H$ steps, so the objective is the success rate $J=\mathbb{E}_{V,x_0}[\max_{t\le H} G(x_t)]$.
The predicate $G$ is not observed, but it is the conjunction of the state changes made in the $K$ stages.
Each stage either moves one object to a target or changes the state of one articulated object.
We therefore describe stage $k$ by a subtask $c_k=(o_k,d_k)$.
The object $o_k$ belongs to the robot's scene and is given by its class and position, and the target $d_k$ is a receptacle (\eg the left plate), a point on the table or an object state (\eg stove on).
The networks that SSB-WM trains for execution use only the robot's own data $\mathcal{D}_R$, which consist of teleoperated demonstrations of other tasks and scripted play in the robot's scenes without any video of another embodiment (\cref{sec:data}).

\subsection{Overview}
\label{sec:overview}
SSB-WM imitates the state change of each stage in two steps (\cref{fig:method}).
The first step is the grounding of the demonstration, in which a parser converts the video $V$ into the subtasks $c_{1:K}$ and locates the object and the target of each subtask in the robot's scene (\cref{sec:bridge}).
The second step is the execution of each subtask, in which a stage-level world model imagines the robot's observation after the subtask, a goal-conditioned policy acts toward this imagined subgoal, and a critic decides when the stage is complete (\cref{sec:swm,sec:exec}).
The two steps meet only at the grounded subtasks, so the parser needs no robot actions and the execution modules need no demonstrator data for training.
The subgoal is expressed in features of the robot's own view with the arm masked out,
\begin{equation}
z_t = E\big(I_t \odot (1-M_t)\big) \in \mathbb{R}^{65\times 384},
\label{eq:obs}
\end{equation}
where the mask $M_t$ is rendered from the robot's kinematic model and $E$ returns the class token and the $8\times 8$ pooled patch tokens of a frozen DINOv2-S encoder~\cite{oquab2024dinov2}.
Masking hides the robot from $z_t$, so a subgoal specifies the object configuration without constraining the arm.

\subsection{Parsing the demonstration}
\label{sec:bridge}
The parser must recover each state change from an uncalibrated monocular video in which the demonstrator occludes the objects it moves.
The parser therefore relies on object positions, which do not depend on the demonstrator's embodiment.
It uses no large language model.
The same pipeline handles people and robot arms.

\paragraph{Object tracks in table coordinates.}
A YOLO11 detector~\cite{jocher2024yolo11} detects the objects in the first frame of $V$, and SAM2~\cite{ravi2024sam2} tracks them with periodic re-detection.
The detector is fine-tuned on images of the robot's own play scenes and thus without any demonstration video.
GroundingDINO~\cite{liu2024groundingdino} and SAM2 segment the demonstrator, and an object position is measured only when the demonstrator covers less than 20\% of the object.
Positions are expressed in the coordinates of the table's bounding box, which gives a common reference without depth or a calibrated demonstration camera.
The same detector runs on the robot's first frame, and the known robot camera projects these detections onto the table.
\looseness=-1

\paragraph{Alignment.}
A 2D similarity transform ${T(p)=\sigma Rp+b}$ with a scale $\sigma>0$, a rotation or reflection $R\in\mathrm{O}(2)$ and a translation $b$ maps a position $p$ in the table frame of the demonstration into that of the robot.
Let $p_i$ and $p'_j$ be the object positions in the two scenes.
We enumerate the hypotheses $T$ defined by two pairs of same-class objects as in RANSAC~\cite{fischler1981random} and match the objects under each hypothesis by Hungarian matching within classes.
We then select
\begin{equation}
T^\star=\arg\max_{T}\,\sum_{i}\mathbf{1}\big[\|T(p_i)-p'_{m_T(i)}\|<\delta\big],
\label{eq:align}
\end{equation}
where $m_T$ is the matching under $T$ and $\delta=7.5$\,cm, before refitting $T^\star$ on the matched pairs.
Because $T^\star$ is fitted to object positions alone, the alignment is invariant to the demonstrator's embodiment and to the demonstration camera.

\paragraph{Detecting stages.}
A pick-and-place is detected when a track rests, moves by more than 15\% of the table width and rests again, or when a track disappears into a container.
Mapping its rest positions by $T^\star$ into the robot's frame gives the object and its target in the robot's scene.
The target is the receptacle whose footprint contains the final rest position, or otherwise the point on the table.
A linear probe trained on the robot's play data classifies the state of each articulated object from DINOv2 features of image crops and thereby detects stages such as turning on a stove.
All rules and thresholds are selected on 160 development videos of the robot's own play from its camera and from random cameras. For WatchAct we add four rules that need no training and use only the object list and the initial object regions that the benchmark provides to every planner.
Each subtask thus identifies its object and target by their positions in the robot's scene, and this grounding resolves the spatial ambiguity of the language plan in \cref{fig:teaser}b.

\subsection{Stage-level world model}
\label{sec:swm}
The policy needs a goal that shows the scene after the subtask in the robot's own view, and the stage-level world model provides it by imagining the robot's observation after stage $k$ as
\begin{equation}
\hat z_k = z_{s_k} + W_\theta\big(z_{s_k},\, u_k,\, \ell_k\big),
\label{eq:swm}
\end{equation}
where $s_k$ is the step at which stage $k$ starts, $u_k$ grounds $c_k$ in the view $z_{s_k}$, $\ell_k$ is a stage instruction rendered from $c_k$ by a template (\eg ``put the soup in the basket''), and the network $W_\theta$ predicts the change of the scene.
As in option and skill models~\cite{sutton1999options,shi2022skimo}, the action of this model is the subtask and one transition spans a whole stage.

\paragraph{Grounded conditioning.}
The grounding $u_k$ tells the world model which object moves and where it goes.
This grounding contains the coverage of each of the $8\times 8$ token cells by the boxes of the object and the articulated object and by the target region, together with the target box and the stage type.
All boxes come from the robot-side detector, so the world model takes nothing from the video except the subtask.
The network $W_\theta$ is a lightweight transformer with 19.7M parameters that takes the scene tokens tagged with their coverage values and the tokens of a frozen sentence encoder~\cite{xiao2024cpack}.
The instruction $\ell_k$ is dropped with probability 0.5 for pick-and-place stages so that $W_\theta$ relies on the boxes, which carry the positions that language loses.

\paragraph{Training and inference.}
We train $W_\theta$ on stage pairs from $\mathcal{D}_R$ with the loss
\begin{equation}
\mathcal{L}_W=\frac{1}{65}\sum_{i=1}^{65} \omega_i\Big(\tfrac{1}{384}\big\|\hat z^{i}-z^{\star i}\big\|^2 + 1-\cos\big(\hat z^{i}, z^{\star i}\big)\Big),
\label{eq:loss}
\end{equation}
where $i$ indexes the tokens, $z_s$ is taken at the start of a stage, $z^\star$ when the object is released or the articulated object reaches its new state, and $\hat z$ is predicted from $z_s$ by \cref{eq:swm}.
A stage changes only part of the tokens, so the weight $\omega_i$ is five times larger for those with $\cos(z_s^i,z^{\star i})<0.9$ and is normalized to a mean of one.
Each stage is imagined from the current observation when it starts, so prediction errors do not accumulate over stages.
The imagined subgoal needs neither image synthesis nor a cross-view translation of the demonstration, so it remains applicable in unseen scenes and to human videos.
Imagining a subgoal costs about a third of a policy query once per stage.

\subsection{Goal-conditioned execution}
\label{sec:exec}
\paragraph{Policy.}
A flow matching policy~\cite{lipman2023flow} $\pi_\phi$ with 116M parameters predicts chunks $A_t$ of 8 actions from its observation $O_t$, which consists of the DINOv2 tokens of $I_t$ and $I^{\mathrm{w}}_t$ and of $q_t$.
The policy is conditioned on $g_k=(\hat z_k,\,\hat z_k-z_t,\,\ell_k,\,u_k)$.
The difference between the imagined subgoal and the current observation shows what remains to be changed, and the grounding $u_k$ locates the object and its target.
The network $f_\phi$ of the policy predicts the velocity along the path $A^\tau=(1-\tau)\,\epsilon+\tau A_t$ from Gaussian noise $\epsilon$ to the actions and is trained with the loss ${\mathcal{L}_\pi=\mathbb{E}_{\tau,\epsilon}\|f_\phi(A^\tau,\tau\mid O_t,g_k)-(A_t-\epsilon)\|^2}$ for $\tau$ drawn uniformly from $[0,1]$.
The training goal is the observation at the end of the current stage or of another demonstration of the same stage.
This choice makes the policy robust to the small differences between an imagined subgoal and the true outcome of the stage.

\paragraph{Critic and stage transitions.}
Since the goal predicate is not observed, a critic $C_\psi$ estimates the probability $\hat y_t=C_\psi(z_t, I^{\mathrm{w}}_t, q_t, \hat z_k, \hat z_k-z_t, \ell_k)$ that the stage is complete by comparing the current observation with the imagined subgoal.
The critic is trained with the binary cross-entropy on the label $y$, which is 1 after the completion of the stage and 0 before it.
The robot moves to the next stage when $\hat y_t>0.5$ at three consecutive queries with the gripper open, and a stage that is not complete after 200 steps is retried once.

\paragraph{Final verification.}
A final verification after the last stage compares the scene with the end of the demonstration, so that a stage missed by the parser can still be recovered.
The critic judges the task against a goal regressed from the first and last demonstration frames after their translation into the robot's view, and the robot executes one more stage toward this goal if the task is incomplete.

\subsection{Training}
\label{sec:data}
The three networks of the second step are trained separately and only on $\mathcal{D}_R$.
The policy and the critic are trained on 9,475 episodes of demonstrations from the four LIBERO suites other than LIBERO-10~\cite{liu2023libero} and of scripted play in the scenes of LIBERO-10 and WatchAct~\cite{watchact2026}.
The world model is trained on 14,994 stage pairs from LIBERO-90 and the play data.
The play data contain most stages of the test tasks, but they contain none of their stage sequences in direct succession and no WatchAct test example, so every test task is unseen in training.
\looseness=-1

%% file: fig/method.tex
\begin{figure*}[t]
\centering
\includegraphics[width=\linewidth]{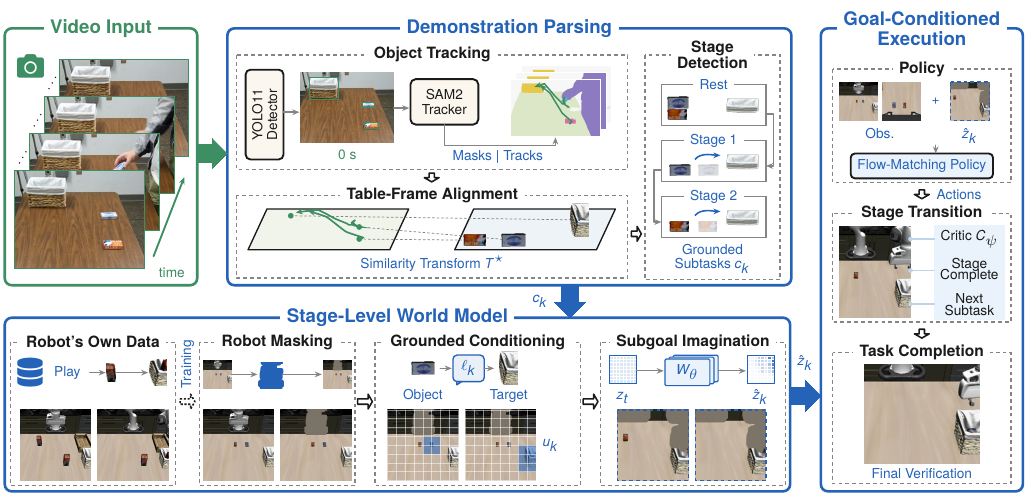}
\caption{\textbf{Overview of SSB-WM.} The parser turns the video into grounded subtasks $c_k$. The world model imagines for each $c_k$ the features $\hat z_k$ of the robot-masked scene after the stage (decoded for illustration), and the policy acts toward $\hat z_k$ until the critic ends the stage.}
\label{fig:method}
\end{figure*}

%% file: sec/4_experiments.tex
\section{Experiments}
\label{sec:exp}
\input{tab/main}

\subsection{Experimental setup}
\label{sec:setup}
\paragraph{Benchmarks.}
LIBERO-10~\cite{liu2023libero} contains ten tasks of one or two stages in nine scenes, and we use the 50 official initial states of each task.
In each episode the robot watches a teleoperated LIBERO-10 demonstration of the same task from another initial state.
The demonstration is recorded from the robot's camera (\textbf{S1}) or from a random camera up to $60^\circ$ away in azimuth (\textbf{S2}).
Demonstrations are also \mbox{re-executed} by another robot (IIWA, UR5e or Kinova3) and recorded from the robot's camera (\textbf{X1}) or the same random camera (\textbf{X2}).
All methods use the same 1,900 episodes, since no other robot completes Mug + Pudding.
This protocol is harder than the standard one, in which policies are trained on 50 demonstrations of every test task and receive its instruction, whereas every task here is unseen in training (\cref{sec:data}).
For real-world human videos we use the 58 Imitation examples of WatchAct~\cite{watchact2026}, each filmed from three cameras and paired with a robot scene in which the task is executed (174 videos).

\paragraph{Metrics.}
We report the success rate (SR), where an episode succeeds if the goal predicates of the task hold within the LIBERO budget of 520 steps.
Prog.\ averages over episodes the maximum fraction of the goal predicates that hold at the same time, and Plan SR is the official WatchAct score of the parsed plans.
We report the mean and standard deviation over three training seeds of the policy where available (\cref{tab:main}).

\paragraph{Baselines.}
We compare SSB-WM with three groups of baselines.
The first is the language-plan baseline (\emph{MLLM plan +~LCBC}), which translates the video into the plan of an MLLM and executes it with language-conditioned behavior cloning (LCBC).
Its policy has our backbone, is trained on the 9,126 episodes of the same data that have stage instructions and shares our critic and our rules for stage transitions.
The second group learns the correspondence between demonstration and robot from data.
We retrain MimicPlay~\cite{wang2023mimicplay} and the policy of UniSkill~\cite{kim2025uniskill} on the robot's own data and train a Vid2Robot-style policy~\cite{jain2024vid2robot} and goal-conditioned behavior cloning (GCBC)~\cite{lynch2019play} with our backbone on our LIBERO data.
The third group consists of hybrids that replace one component of SSB-WM by its standard alternative.
They execute the MLLM plan with our world model and policy, execute our parsed subtasks with LCBC, or use the demonstration frame at the end of each parsed stage as the subgoal.
\Cref{sec:ablations} further compares subgoal images generated by an image editor fine-tuned on our stage pairs as in SuSIE~\cite{black2024susie}, goal features regressed from the demonstration frames, and outcomes retrieved from the robot's own data.
The public LIBERO checkpoint of $\pi_{0.5}$~\cite{pi2025pi05} executes the MLLM plans on WatchAct as a reference.

\input{fig/general}

\subsection{Comparison with baselines}
\label{sec:main}
\Cref{tab:main}a compares SSB-WM with the baselines on the 1,900 LIBERO-10 episodes, and SSB-WM achieves the best non-oracle result in every column.
SSB-WM succeeds in \oursAvg\% of the episodes, more than twice the success rate of MLLM plan +~LCBC (\bAvg\%).
SSB-WM also achieves the best average rank over the ten tasks (2.30) and the best result for every demonstration source, and it outperforms the baselines without our components on eight of the ten tasks.
It satisfies more goal predicates than any baseline without our components (Prog.\ \oursProg\% against at most 41.4\%).
The four methods that learn the correspondence all stay below 7\%, which indicates that a correspondence learned on other tasks does not transfer to new ones.
SSB-WM even exceeds a language-conditioned policy that receives the ground-truth stage instructions on S1 (\oursSone\% \vs \gtTextSone\%), and with ground-truth subtasks it reaches \privSone\%.
An imagined subgoal thus conveys a task better than language, which leaves the final configuration of the scene open.
The three hybrids fall below SSB-WM and above every method without our components in Avg.\ SR, which indicates that the grounded subtasks and the imagined subgoals both contribute.
The Two Mugs task shows the effect of resolving the spatial ambiguity, since two similar mugs must go to two plates.
The two methods that follow the MLLM plan reach at most 23.5\% on this task, and SSB-WM reaches 90.8\%.

\subsection{Robustness to viewpoint, embodiment and scene changes}
\label{sec:robust}
\Cref{fig:general} examines how the success rate depends on the camera, the demonstrator and the robot's scene.
SSB-WM leads in every azimuth bin and for every demonstrator (\cref{fig:general}a and b).
On the nine tasks with all sources, SSB-WM retains 95\% of its success rate when another robot or a new camera replaces the robot's own demonstration and camera (S1).
MLLM plan +~LCBC retains 80\% and falls to 11.0\% when another robot is filmed from a new camera, and the four methods that learn the correspondence retain at most 49\%.
This robustness follows from the design of SSB-WM, in which the world model and the policy see the demonstration only through the grounded subtasks and the final verification.
SSB-WM also stays ahead when the lighting or the textures of the robot's scene change or distractor objects are added (\cref{fig:general}c), with 25.8--36.0\% against at most 21.6\% for the two language-conditioned policies.
The parser is robust to the same changes of the demonstration, since its recall changes by at most 1.6 points, compared with up to 5.9 points for the MLLM plan.

\input{tab/bridge}
\input{fig/qual_wa}

\subsection{Real-world human videos}
\label{sec:reading}
\paragraph{Parsing.}
\Cref{tab:bridge} compares our parser with the MLLM plan.
The plan misses or misplaces more than a third of the LIBERO-10 stages, while our parser tracks object motion and object states and recovers 83.1\% of the stages with a precision of 91.4\%.
The parser generalizes to real-world human videos, even though its detector has never seen a real image of these objects.
It recovers \waGeoR\% of the placements against \waMllmR\% for the plan and leads from every camera by 29 to 41 points.
On the official Plan SR our parser reaches \waOfficial\% with the same scene information and no human video in training (\cref{tab:main}b).
The four rules were written after a first parse of these videos had been scored, and the parser reaches 31.7\% without them.
With the rules it outperforms the 8B MLLM that writes the plans of our baseline (\waOfficialMllm\%) and every MLLM evaluated by WatchAct~\cite{watchact2026}, of which GPT-5.1 scores highest (33.4\%).
It also performs on par with the concurrent IAE~\cite{iae2026} (46.6\%), which was designed for this benchmark.
Adding the MLLM plan to our parser lowers five of its six scores (\cref{tab:bridge}), so SSB-WM needs no large language model.
\looseness=-1

\paragraph{Closed-loop execution.}
The WatchAct tasks are executed in the benchmark's robot scenes, where the robot's own data contain scripted play.
From the human video alone (\cref{fig:qual_wa}), SSB-WM completes \waClOurs\% of the tasks, over three times the 6.9\% of MLLM plan +~LCBC and more than twice the \waClBase\% of the public $\pi_{0.5}$ checkpoint, which has not seen these scenes.
With the ground-truth plan SSB-WM completes \waClPriv\% of the tasks and LCBC 7.5\%, which indicates that most of the gain comes from goal-conditioned execution with imagined subgoals.
Demonstration frames of the human videos reach 15.7\% as subgoals, and goal regression is not applicable because its cross-view translation rejects all 174 human videos.
Imagined subgoals match generated subgoal images (23.8\%) at less than a tenth of the cost.

\input{tab/ablation}
\input{tab/subgoal}

\subsection{Ablation study}
\label{sec:ablations}
\Cref{tab:ablation} analyzes the contribution of each component on the 1,900 LIBERO-10 episodes, and every removal it lists lowers the success rate for every demonstration source.

\paragraph{Effect of stages and grounded subtasks.}
Regressing the final scene from the demonstration as a single goal gives 4.0\% success, so stage-level subgoals are essential for multi-stage tasks.
With the world model and the policy fixed, the subtasks of the MLLM plan give \mllmCmdsAvg\%, while our parsed subtasks give 38.6\%.
Our parser thus closes more than half of the gap to ground-truth subtasks on S1 (\privSone\%).

\paragraph{Effect of the world model.}
The imagined features reach a cosine similarity of 0.878 with the true outcome on the changed tokens of 863 held-out LIBERO-10 stages.
The nearest stage outcome in the robot's own data reaches 0.848, and the world model exceeds it when trained on a quarter of the stage pairs (0.859).
With an eighth of the pairs SSB-WM retains 93\% of its success on S1 (36.6\% against 39.2\%).
Removing the world model from the policy and the critic lowers the success from 38.3\% without final verification to 32.8\%, so imagined subgoals improve execution.

\input{fig/wm_unseen_row}
\paragraph{Comparison of subgoal sources.}
\Cref{tab:subgoal} replaces only the subgoal source of SSB-WM, and imagined subgoals lead in both controlled settings.
When the grounding input and the final verification are removed, the subgoal carries all information about the subtask, and imagined subgoals reach 34.5\% against at most 31.4\% for the other sources.
The advantage of the world model grows in unseen scenes, where the subgoal models are retrained without any stage pair from the nine LIBERO-10 scenes.
The world model still completes 26.5\% of the episodes, while the goal regressor reaches 21.2\%, and the image editor and retrieval fall to 19.7\% and 16.1\%.
The decoded imagined subgoal is closer to the true outcome than the retrieved one in 799 of the 863 held-out stages (\cref{fig:wm_unseen}), and its mean PSNR is 19.7\,dB against 16.4\,dB.
In the full system on the scenes seen in training, all subgoals in the robot's own view perform within two points (37.9--39.8\%), which indicates that the policy accepts any such subgoal once the subtasks are grounded.
The world model is the source that stays reliable in unseen scenes and on human videos, at less than a tenth of the inference time of image generation.

\paragraph{Execution.}
The grounding input of the policy and the final verification compensate for each other, since removing either one alone leaves the success unchanged, while removing both lowers it to 34.5\%.
Critic thresholds from 0.3 to 0.7 change the success by at most 1.2 points.
A larger policy gains 7.9 points with imagined subgoals but not with language instructions, which suggests that imagined subgoals scale with the capacity of the policy.

%% file: tab/main.tex
\begin{table*}[t]
\centering
\caption{\textbf{Comparison with baselines.} (a) Average results on 1,900 LIBERO-10 episodes, where S and X denote the same robot and other robots, and 1 and 2 denote the robot's camera and a new camera. Rel.\ is the success rate with another robot or a new camera relative to S1. (b) Official Plan SR and closed-loop SR on the 174 WatchAct human videos, where the three MLLMs are the best of the nine reported by WatchAct~\cite{watchact2026}. Oracle rows receive ground-truth (GT) instructions or subtasks and are evaluated on S1 in (a). Rows with $\pm$, the SSB-WM oracle and the SSB-WM and demo-frame rows of (b) are three-seed means. SSB-WM is the best non-oracle method in every column.}
\label{tab:main}
\fontsize{7.5}{9}\selectfont
\setlength{\tabcolsep}{4.0pt}
\renewcommand{\arraystretch}{0.96}
\begin{tabular}[t]{@{}lcccccccc@{}}
\toprule
\textbf{(a) LIBERO-10} & & & & \multicolumn{5}{c}{Demonstration source} \\
\cmidrule(l){5-9}
Method & \textbf{Avg.\ SR} $\uparrow$ & \textbf{Avg.\ Rank} $\downarrow$ & Prog.\ $\uparrow$ & S1 & S2 & X1 & X2 & Rel.\ $\uparrow$ \\
\midrule
LCBC + GT instructions (oracle) & -- & -- & 54.8 & \gtTextSone & -- & -- & -- & -- \\
SSB-WM + GT subtasks (oracle) & -- & -- & 66.0 & \privSone & -- & -- & -- & -- \\
\midrule
UniSkill~\cite{kim2025uniskill} (CoRL'25) & 0.1 & 8.60 & 6.4 & 0.2 & 0.0 & 0.0 & 0.0 & 0.00 \\
MimicPlay~\cite{wang2023mimicplay} (CoRL'23) & 4.3 & 6.55 & 21.1 & 7.6 & 1.4 & 5.3 & 2.7 & 0.39 \\
Vid2Robot-style~\cite{jain2024vid2robot} (RSS'24) & 3.7 & 6.40 & 30.6 & 6.4 & 0.6 & 6.0 & 1.8 & 0.40 \\
GCBC~\cite{lynch2019play} (CoRL'19) & 6.3 & 4.90 & 32.0 & 10.4 & 3.0 & 8.0 & 3.8 & 0.49 \\
MLLM plan + LCBC & 17.1\std{3.1} & 4.45 & 41.4 & 20.2 & 17.7 & 19.3 & 11.0 & 0.80 \\
MLLM plan + our execution & 20.3 & 4.50 & 39.3 & 22.2 & 22.0 & 21.6 & 15.1 & 0.83 \\
Our parser + LCBC & 25.4 & 4.25 & 46.6 & 26.0 & 21.8 & 25.8 & 28.2 & 0.94 \\
Our parser + demo-frame goals & 30.6\std{1.7} & 3.05 & 50.9 & 37.3 & 20.7 & 38.5 & 26.4 & 0.74 \\
\rowcolor{oursrow}
\textbf{SSB-WM (Ours)} & \textbf{\oursAvg}\std{\oursStd} & \textbf{2.30} & \textbf{\oursProg} & \textbf{\oursSone} & \textbf{\oursStwo} & \textbf{\oursXone} & \textbf{\oursXtwo} & \textbf{\oursRel} \\
\bottomrule
\end{tabular}%
\hfill
\begin{tabular}[t]{@{}lcc@{}}
\toprule
\textbf{(b) WatchAct} & \multicolumn{2}{c}{Human videos} \\
\cmidrule(l){2-3}
Method & Plan SR $\uparrow$ & SR $\uparrow$ \\
\midrule
LCBC + GT instructions (oracle) & -- & 7.5 \\
SSB-WM + GT subtasks (oracle) & -- & \waClPriv \\
\midrule
Gemini-3.1-Pro & 30.0 & -- \\
GPT-5.4 & 32.8 & -- \\
GPT-5.1 & 33.4 & -- \\
$\pi_{0.5}$~\cite{pi2025pi05} + MLLM plan & \waOfficialMllm & \waClBase \\
MLLM plan + LCBC & \waOfficialMllm & 6.9 \\
MLLM plan + our execution & \waOfficialMllm & 19.5 \\
Our parser + LCBC & \textbf{\waOfficial} & 5.2 \\
Our parser + demo-frame goals & \textbf{\waOfficial} & 15.7 \\
\rowcolor{oursrow}
\textbf{SSB-WM (Ours)} & \textbf{\waOfficial} & \textbf{\waClOurs} \\
\bottomrule
\end{tabular}
\end{table*}

%% file: fig/general.tex
\begin{figure*}[t]
\centering
\includegraphics[width=0.95\linewidth]{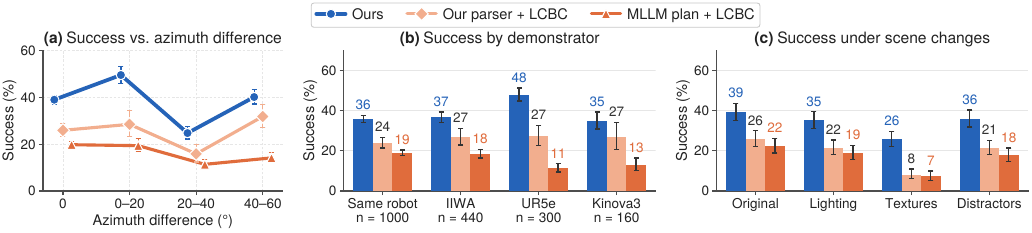}
\caption{\textbf{Effect of viewpoint, embodiment and scene changes.} (a)~LIBERO-10 success against the azimuth difference between the demonstration and robot cameras, with S1 and X1 at 0$^\circ$, and S2 and X2 elsewhere. (b)~Success by demonstrator over $n$ episodes per seed. (c)~Success on the 500 S1 episodes of the first training seed when the lighting or the textures of the robot's scene change or distractor objects are added. Error bars show Wilson 95\% intervals. SSB-WM and MLLM plan +~LCBC pool three seeds in (a) and (b).}
\label{fig:general}
\end{figure*}

%% file: tab/bridge.tex
\begin{table}[t]
\centering
\caption{\textbf{Parsing accuracy.} Recall (R) and precision (P) in \% on 190 LIBERO-10 demonstrations and 174 WatchAct human videos. Exact is the share of videos whose entire subtask list is correct.}
\label{tab:bridge}
\footnotesize
\setlength{\tabcolsep}{4pt}
\begin{tabular}{@{}lcccccc@{}}
\toprule
& \multicolumn{3}{c}{LIBERO-10 $\uparrow$} & \multicolumn{3}{c}{WatchAct $\uparrow$} \\
\cmidrule(lr){2-4}\cmidrule(l){5-7}
Parser & R & P & Exact & R & P & Exact \\
\midrule
MLLM plan~\cite{bai2025qwen3vl} & 62.8 & 68.1 & 37.9 & 43.2 & 44.2 & 31.6 \\
Ours + MLLM plan & 79.4 & \textbf{92.9} & 60.5 & 67.9 & 74.6 & 37.9 \\
\rowcolor{oursrow}
\textbf{Ours} & \textbf{83.1} & 91.4 & \textbf{61.6} & \textbf{77.5} & \textbf{80.5} & \textbf{46.0} \\
\bottomrule
\end{tabular}
\end{table}

%% file: fig/qual_wa.tex
\begin{figure}[t]
\centering
\includegraphics{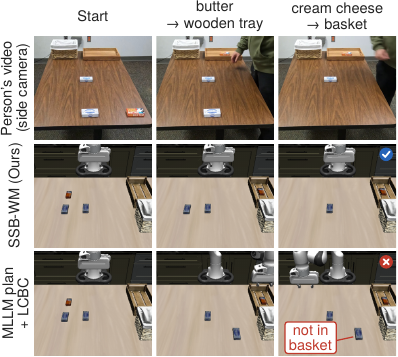}
\caption{\textbf{From a human video to the robot.} A WatchAct video from the side camera (top) and the robot in its own scene with SSB-WM (middle) and with MLLM plan +~LCBC (bottom). Column titles give the parsed subtasks, and the bottom row shows the baseline after the butter is placed and at the end of the episode. SSB-WM reproduces the person's state changes in its own scene, while the baseline leaves the cream cheese on the table.}
\label{fig:qual_wa}
\end{figure}

%% file: tab/ablation.tex
\begin{table}[t]
\centering
\caption{\textbf{Ablation of components.} Success rate (\%) on 1,900 LIBERO-10 episodes with the first training seed. Each removal lowers the success rate for every demonstration source.}
\label{tab:ablation}
\footnotesize
\setlength{\tabcolsep}{3.5pt}
\renewcommand{\arraystretch}{0.96}
\begin{tabular}{@{}lccccc@{}}
\toprule
Configuration & S1 & S2 & X1 & X2 & Avg. $\uparrow$ \\
\midrule
\rowcolor{oursrow}
\textbf{SSB-WM (Ours)} & \textbf{39.2} & \textbf{34.0} & \textbf{41.1} & \textbf{40.7} & \textbf{38.6} \\
w/o grounding + verification & 36.6 & 30.6 & 34.0 & 37.1 & 34.5 \\
w/o world model + verification & 34.0 & 29.6 & 34.4 & 33.6 & 32.8 \\
w/o parser (MLLM plan) & 22.2 & 22.0 & 21.6 & 15.1 & 20.3 \\
w/o stages (final goal only) & 3.4 & 5.0 & 2.9 & 4.7 & 4.0 \\
\bottomrule
\end{tabular}
\end{table}

%% file: tab/subgoal.tex
\begin{table}[t]
\centering
\caption{\textbf{Comparison of subgoal sources.} Success rate (\%) with only the subgoal source replaced. The first two columns remove the grounding input and the final verification with the first training seed, and the last two are three-seed means of the full system. Imagined subgoals are the best in both controlled settings.}
\label{tab:subgoal}
\footnotesize
\setlength{\tabcolsep}{3.5pt}
\renewcommand{\arraystretch}{0.96}
\begin{tabular}{@{}lcccc@{}}
\toprule
& \multicolumn{3}{c}{LIBERO-10 $\uparrow$} & WatchAct $\uparrow$ \\
\cmidrule(lr){2-4}\cmidrule(l){5-5}
Subgoal source & \shortstack{Unseen\\scenes} & \shortstack{w/o\\grounding} & Full & \shortstack{Human\\videos} \\
\midrule
Demonstration frame & -- & 24.1 & 30.6 & 15.7 \\
Retrieved outcome & 16.1 & 31.4 & -- & -- \\
Regressed goal & 21.2 & -- & \textbf{39.8} & n/a \\
Generated image~\cite{black2024susie} & 19.7 & 28.1 & \textbf{39.8} & \textbf{\waClOurs} \\
\rowcolor{oursrow}
\textbf{Imagined (Ours)} & \textbf{26.5} & \textbf{34.5} & \oursAvg & \textbf{\waClOurs} \\
\bottomrule
\end{tabular}
\end{table}

%% file: fig/wm_unseen_row.tex
\begin{figure}[t]
\centering
\includegraphics{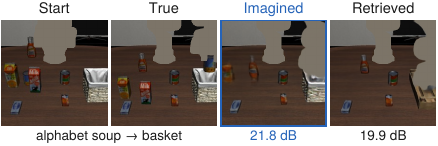}
\caption{\textbf{Imagined subgoal in an unseen scene.} Median receptacle stage without the LIBERO-10 scenes in training and retrieval, decoded and shown with the PSNR to the true outcome.}
\label{fig:wm_unseen}
\end{figure}

%% file: sec/5_conclusion.tex
\section{Conclusion}
\label{sec:conclusion}
We present the Semantic-Stage Bridged World Model (SSB-WM), a framework that imitates a multi-stage manipulation task from a single third-person video by reproducing the state change of each stage.
Its parser grounds each change as a subtask in the robot's scene without using a large language model, and this grounding resolves the spatial ambiguity of language plans.
Its stage-level world model imagines the outcome of each subtask in the robot's own view, and this outcome serves as the policy's subgoal and the critic's reference.
Since parsing and execution meet only at the grounded subtasks, SSB-WM is trained only on the robot's own data and requires no paired data.
SSB-WM more than doubles the success rate of a language-plan baseline on unseen LIBERO-10 tasks and retains 95\% of its success rate when the demonstrator or the camera changes.
It completes over three times as many tasks as this baseline when imitating real-world human videos, and its imagined subgoals generalize better to unseen scenes than other subgoal sources.

%% file: sec/6_llm_statement.tex
\section*{LLM Usage Statement}
We used Claude (Anthropic) to write code and to design, run and analyze experiments.\par